\documentclass[11pt]{article}

\usepackage[final]{acl}

\usepackage{times}
\usepackage{latexsym}

\usepackage[T1,T5]{fontenc}

\usepackage[utf8]{inputenc}

\usepackage{microtype}

\usepackage{inconsolata}

\usepackage{graphicx}
\usepackage{amsmath} 

\usepackage{pgfplots} \pgfplotsset{compat=1.18}
\usepackage{xcolor}
\definecolor{cRew}{HTML}{0072B2}   %
\definecolor{cTrs}{HTML}{D55E00}   %

\usepackage{tcolorbox}
\usepackage{ragged2e}  %
\usepackage{xcolor}
\usepackage{caption}

\usepackage{multirow}
\usepackage[flushleft]{threeparttable}
\usepackage{pgfplots, pgfplotstable}
\usepackage{amssymb}
\usepackage{algpseudocode}
\usepackage{algorithm}
\usepackage{mathalpha}
\usepackage{mathtools}
\usepackage{relsize}
\usepackage{tabularx}
\usepackage{siunitx}

\usepackage{booktabs}

\usepackage[USenglish]{babel}

\title{Rewriting Your Own Draft: When and Why It Helps in Document-Level Translation}

\author{
  Huy Hien Vu \quad
  Van-Hien Tran \quad
  Masao Utiyama \\
  National Institute of Information and Communications Technology (NICT) \\
  \texttt{\{vuhuyhien, tran.vanhien, mutiyama\}@nict.go.jp}
}

\begin{document}
\maketitle
\begin{abstract}
Revising a model's own output without external feedback on its errors is generally ineffective \citep{huang2024}, yet in document-level translation rewriting a sentence-level draft outperforms direct translation. Whether this comes from the extra decoding pass or from the context the rewrite is given cannot be told from a comparison at a single context size. We therefore treat the amount of context as an experimental variable and compare the two formulations across five instruction-tuned LLMs from two families. Direct translation degrades as context grows, losing 4.50 COMET and 7.47 BLEU for the strongest model and confirming a known effect \citep{peng-etal-2025-investigating}, while rewriting loses little.  With no context beyond the sentence itself, the margin is negligible or negative for the strongest models, so its advantage comes from degrading less as context grows, not from the extra pass. Rewriting changes a growing share of the draft as more context is supplied, up to a quarter of its tokens, while its score varies by less than a point.
\end{abstract}
\section{Introduction}
\label{sec_intro}

In document-level machine translation with a large language model, the model is given a span of source text and asked to translate it directly \citep{wang2023, cui2024, wu2024}. The size of that span is a parameter that substantially affects the outcome. Translation quality falls as the span grows longer \citep{peng-etal-2025-investigating}, and the information needed to translate a sentence may sit in the middle of the input, where models use it least \citep{liu2024lost}.

An alternative is to translate each sentence on its own and then revise the result given the surrounding sentences. Refinement of this kind improves document-level translation, whether guided by human corrections \citep{koneru2024} or learned from intermediate translations \citep{dong2025}.  We study the plainest form, in which the model receives only the source and its own draft, and which we call rewriting. Revision under that condition, with no feedback on its errors, is usually found to gain little \citep{huang2024}.

However, we find that revision in this form does help, and two things could account for the improvement. The model gets an extra decoding pass in which to repair whatever the draft got wrong, and it gets the surrounding context, which was not available when the draft was produced. A comparison at a single amount of context cannot separate the two.

We therefore treat the amount of context as the experimental variable, supplying it as a window of consecutive source sentences and varying that window from one to seven. On English--Vietnamese we run both formulations at every window size with five instruction-tuned models spanning 1B to 14B parameters in two families, training a separate adapter for each combination so that every point is a matched comparison. Main results at a single window size cover three translation directions from two corpora.

Direct translation and rewriting diverge as the window grows. Direct translation degrades, by 4.50 COMET and 7.47 BLEU for the strongest model we evaluate, while rewriting loses little. At a window of one sentence, where the rewrite sees nothing the draft did not, the margin between them is negligible or negative for the strongest models. The advantage of rewriting is therefore the result of smaller degradation as context grows, and not the product of a second pass.

Rewriting still revises the draft, and more so as context grows. Given no context it changes 4.2\% of the tokens in the draft, and given six sentences it changes 24.0\%, while its own score varies by less than a point over the same range. A sentence-level metric registers very little of what the revision does.
Our contributions are:
\begin{itemize}
\itemsep0em
  \item Rewriting is insensitive to the amount of context supplied, while direct translation degrades as it grows. We measure this across five models, three translation directions and two metrics.
  \item We decompose the margin between the two, separating the effect of an extra decoding pass from the effect of the context, anchored at a window size where the second is absent by construction.
  \item Rewriting revises up to a quarter of its draft as context grows, while sentence-level metrics record almost none of the change.
\end{itemize}

We do not claim that rewriting translates better. Compared at the window size that suits each best, the difference between them is small. What rewriting provides is insensitivity to a choice that otherwise costs a substantial amount of quality.

\section{Background}
\label{sec_background}

\subsection{Context-Aware Machine Translation}
\label{sec_context_aware_mt}
Sentence-level MT translates each sentence independently and cannot resolve phenomena whose scope extends past the sentence boundary, such as lexical cohesion, anaphora, and discourse connectives. Context-aware MT conditions the translation of a sentence on the surrounding document. We assume that each source sentence is translated into exactly one target sentence, and write a source document as
$\boldsymbol{\underline{x}} = (\boldsymbol{x}^1, \ldots, \boldsymbol{x}^{n})$
of $n$ sentences with translation
$\boldsymbol{\underline{y}} = (\boldsymbol{y}^1, \ldots, \boldsymbol{y}^{n})$,
so that $\left\langle \boldsymbol{\underline{x}}, \boldsymbol{\underline{y}} \right\rangle$
is a parallel document and each
$\left\langle \boldsymbol{x}^k, \boldsymbol{y}^k \right\rangle$ a parallel
sentence pair. The document-level translation probability factorizes over
sentences:
\begin{align}
\label{eq_doc_prob}
    p(\boldsymbol{\underline{y}} \mid \boldsymbol{\underline{x}}; \theta)
    = \prod_{k=1}^{n} p(\boldsymbol{y}^k \mid \boldsymbol{y}^{<k}, \boldsymbol{\underline{x}}; \theta),
\end{align}
where $\boldsymbol{y}^{<k}$ stands for the translations of the preceding sentences. Each factor in turn decomposes over target tokens:
\begin{align}
\label{eq_sent_prob}
    p(\boldsymbol{y}^k \mid \boldsymbol{y}^{<k}, \boldsymbol{\underline{x}}; \theta)
    = \prod_{t=1}^{|\boldsymbol{y}^k|} p(y^k_t \mid \boldsymbol{y}^k_{<t}, \boldsymbol{y}^{<k}, \boldsymbol{\underline{x}}; \theta),
\end{align}
where $y^k_t$ is the $t$-th token of $\boldsymbol{y}^k$ and
$\boldsymbol{y}^k_{<t}$ its partial translation. At inference the model searches for
\begin{align}
    \label{eq_inference}
    \boldsymbol{\hat{\underline{y}}} = \operatorname*{arg\,max}_{\boldsymbol{\underline{y}}}\,
    p(\boldsymbol{\underline{y}} \mid \boldsymbol{\underline{x}}; \theta),
\end{align}
usually approximated by beam search or greedy decoding.

\subsection{Translation with LLMs}
\label{sec_llm_mt}
Translation with an LLM is cast as conditional generation: the source is embedded in a prompt and the target is produced token by token,
\begin{align}
    \label{eq_llm_mt}
    \boldsymbol{\hat{\underline{y}}} = \operatorname*{arg\,max}_{\boldsymbol{\underline{y}}}
    \prod_{t=1}^{T}
    p(y_t \mid \boldsymbol{y}_{<t}, \mathrm{Prompt}(\boldsymbol{\underline{x}}); \theta),
\end{align}
where $\mathrm{Prompt}(\cdot)$ is a template that embeds the source $\boldsymbol{\underline{x}}$ together with an instruction to translate it, $y_t$ is the $t$-th generated token, and $T$ the length of the output. Whatever the prompt carries is the only context the model has when it translates a given sentence.

\subsection{Automatic Post-Editing with LLMs}
\label{sec_ape_llm}
Automatic Post-Editing (APE) improves a draft translation produced by an existing system rather than translating from scratch. Given the source $\boldsymbol{\underline{x}}$ and a draft $\boldsymbol{\underline{y}}'$, the LLM acts as an editor:
\begin{align}
    \label{eq_llm_ape}
    \boldsymbol{\hat{\underline{y}}} = \operatorname*{arg\,max}_{\boldsymbol{\underline{y}}}
    \prod_{t=1}^{T}
    p(y_t \mid \boldsymbol{y}_{<t}, \mathrm{Prompt}(\boldsymbol{\underline{x}}, \boldsymbol{\underline{y}}'); \theta),
\end{align}
with the prompt now carrying both the source and the draft. Because the draft is produced one sentence at a time, it cannot account for anything outside the sentence being translated, and errors of cross-sentential consistency survive into it. Document-level APE offers a route to correcting them, since the editor sees material the drafter did not. We depart from the standard APE setting in one respect: the draft is not supplied by a separate system, but produced by the same model that later revises it.

\section{Experiments}

\subsection{Dataset}

We conduct experiments on the English--Vietnamese and English--Spanish portions of the multilingual TED Talks dataset \citep{qi2018}, and on the En--De dataset from IWSLT 2017 \citep{maruf2019}, the split used in prior work on document-level translation. Dataset statistics are given in Table~\ref{tab_data_stats}.
\begin{table}[t]
    \centering
    \small
    \begin{tabular}{@{}lrrr@{}}
        \toprule
         & \multicolumn{3}{c}{Sentences} \\
        \cmidrule(lr){2-4}
        Direction & Train & Dev & Test \\
        \midrule
        En--Vi & 171,994 & 4,645 &4,391 \\
        En--Es & 193,936 & 4,179 &5,505\\
        En--De & 206,111 & 8,996 &2,271 \\
        \bottomrule
    \end{tabular}
    \caption{Dataset statistics. En--Vi and En--Es are taken from the
    multilingual TED Talks corpus of \citet{qi2018}; En--De from IWSLT 2017
    \citep{maruf2019}.}
    \label{tab_data_stats}
\end{table}

\subsection{Experiment Settings}
\paragraph{Translation Setting}
We adopt the context-aware translation setting ($m$-to-$m$) utilized in previous works \citep{zhang20, vu2024}. The prompt of Eq.~\eqref{eq_llm_mt} carries a window of $m$ consecutive source sentences ending at the sentence to be translated, which therefore has $m-1$ sentences of preceding context. Windows at the start of a document are shortened rather than padded, so the same set of sentences is scored at every value of $m$. We use $m{=}4$ for the main results on all three directions. In Section~\ref{sec_window} we additionally vary $m$ from 1 to 7, on En--Vi only, because a separate adapter is trained for every combination of system, window size and model.

\paragraph{Systems}
We compare two ways of using the same model over the same windows. \textbf{TransDoc} translates the source window directly, following Eq.~\eqref{eq_llm_mt}. \textbf{Rewrite} first translates every sentence of the document in isolation with the same model, then revises the window in a single pass given both the source and the drafts, following Eq.~\eqref{eq_llm_ape}. Both systems produce $m$ target sentences and both are scored on the last of them, so the two carry the same output burden. Neither is proposed here as a new method: they differ only in how the input is presented, with the model, the data and the adaptation budget held fixed.

\paragraph{LLMs}

We evaluate five instruction-tuned LLMs, ranging from 1B to 14B
parameters and drawn from two model families: Qwen2.5-1.5B-Instruct (Qwen 2.5 1.5B), Qwen2.5-3B-Instruct (Qwen 2.5 3B), Qwen2.5-14B-Instruct (Qwen 2.5 14B) \citep{qwen2025qwen25technicalreport}, Llama-3.2-1B-Instruct (Llama 3.2 1B) and Llama-3.2-3B-Instruct (Llama 3.2 3B) \citep{grattafiori2024llama}. Covering two families lets us separate effects of scale from effects specific to a single family.
\paragraph{Format Alignment}
Identifying the translation of the final source sentence requires the model to generate exactly $m$ target sentences in the same order as the source. LLMs do not do this reliably: they may reorder or merge sentences, or add extra text such as reasoning steps. We follow \citet{li2024crosslingual} and train a lightweight LoRA adapter \citep{hu22} to unify the output format. The adapters are trained only on the validation set, each example pairing
a prompt with the reference target sentences of its window in the required form; the test set is never used in training, and no reference is available at inference. A separate adapter is trained for each combination of system, window size and model, using the same data and the same settings in every case, so neither system receives more adaptation than the other. The full pipeline is re-run for each window size, which means the sentence-level stage that produces the draft is also retrained each time. Implementation details are given in Appendix~\ref{sec:appendix_format}.

\paragraph{Hyperparameters}
We use greedy decoding for all LLM inference. Adapter settings and the
full prompts are given in Appendices~\ref{sec:appendix_format} and~\ref{sec:appendix_prompts}.

\subsection{Metrics}
We employ SacreBLEU \citep{post2018}\footnote{SacreBLEU 2.6.0, one reference, mixed case, \texttt{13a} tokenizer, exponential smoothing.} and COMET\footnote{COMET-22-DA model (\textit{wmt22-comet-da})} \citep{rei-etal-2022-comet} to assess translation quality, the latter for its closer correlation with human judgement \citep{freitag2022}. Both are computed at the sentence level. The $m-1$ preceding sentences serve as context only and are not scored. If an output does not contain exactly $m$ sentences, its last sentence is scored, for both systems alike. We report significance with paired bootstrap resampling \citep{koehn2004}.
\begin{table*}[t]
\centering
\small
\begin{tabular}{@{}llcccccc@{}}
\toprule
 & & \multicolumn{2}{c}{En--Vi} & \multicolumn{2}{c}{En--Es} & \multicolumn{2}{c}{En--De} \\
\cmidrule(lr){3-4}\cmidrule(lr){5-6}\cmidrule(lr){7-8}
Model & System & COMET$\uparrow$ & BLEU$\uparrow$ & COMET$\uparrow$ & BLEU$\uparrow$ & COMET$\uparrow$ & BLEU$\uparrow$ \\
\midrule
\multirow{2}{*}{Llama-3.2 1B}  & TransDoc & 76.57 & 20.98 & 78.03 & 28.14 & 68.15 & \textbf{18.50} \\
                               & Rewrite  & \textbf{76.83} &\textbf{21.17} & \textbf{79.04}\textsuperscript{$\ast$} &\textbf{29.72}\textsuperscript{$\ast$} & \textbf{68.43} & 18.21\\
\midrule
\multirow{2}{*}{Llama-3.2 3B}  & TransDoc & 78.99 &25.37 & 81.74 &34.82 & 72.92 &21.43 \\
                               & Rewrite  & \textbf{79.94}\textsuperscript{$\ast$} &\textbf{26.65}\textsuperscript{$\ast$} & \textbf{82.88}\textsuperscript{$\ast$} &\textbf{37.60}\textsuperscript{$\ast$} & \textbf{74.56}\textsuperscript{$\ast$} &\textbf{24.33}\textsuperscript{$\ast$} \\
\midrule
\multirow{2}{*}{Qwen2.5 1.5B}  & TransDoc & 79.02 & 25.70 & 80.83 &32.27 &69.49 &19.78 \\
                               & Rewrite  & \textbf{79.48}\textsuperscript{$\ast$} &\textbf{26.35}\textsuperscript{$\ast$} & \textbf{81.16}\textsuperscript{$\ast$} & \textbf{33.66}\textsuperscript{$\ast$}&\textbf{70.68}\textsuperscript{$\ast$} & \textbf{20.71}\textsuperscript{$\ast$}\\
\midrule
\multirow{2}{*}{Qwen2.5 3B}    & TransDoc & 80.61 &27.84 & 82.41 &36.40 &73.15 &22.84 \\
                               & Rewrite  & \textbf{81.20}\textsuperscript{$\ast$} &\textbf{28.58}\textsuperscript{$\ast$} & \textbf{83.17}\textsuperscript{$\ast$} & \textbf{38.02}\textsuperscript{$\ast$}&\textbf{74.07}\textsuperscript{$\ast$} &\textbf{23.17}\textsuperscript{$\ast$} \\
\midrule
\multirow{2}{*}{Qwen2.5 14B}   & TransDoc & 80.76 &29.26 & 83.58 &39.24 & 76.94 &27.13 \\
                               & Rewrite  & \textbf{82.37}\textsuperscript{$\ast$} &\textbf{31.65}\textsuperscript{$\ast$} & \textbf{84.78}\textsuperscript{$\ast$} &\textbf{43.34}\textsuperscript{$\ast$} & \textbf{77.61}\textsuperscript{$\ast$} & \textbf{28.01}\textsuperscript{$\ast$}\\
\bottomrule
\end{tabular}
\caption{COMET and BLEU at $m{=}4$. Rewriting outperforms direct
translation in every configuration except one, BLEU for Llama-3.2 1B on
En--De. $^{*}$ marks differences that are significant under paired
bootstrap resampling ($p<0.05$).}
\label{tab_main}
\end{table*}
\subsection{Results}

Table~\ref{tab_main} reports COMET and BLEU at $m{=}4$ for all five models on the three translation directions. Rewriting outperforms direct translation in every configuration except one, BLEU for Llama-3.2 1B on En--De. Under COMET the margins range from 0.26 to 1.64.

The margin does not follow model scale at this window size. Qwen2.5 14B has the largest margin on the two TED directions, 1.61 on En--Vi and 1.20 on En--Es, but only 0.67 on En--De, where Llama-3.2 3B gains most. Model family does not explain the pattern either. At 3B parameters Llama-3.2 gains more than Qwen2.5 on both TED directions. A single window size is not enough to show how rewriting interacts with model scale.

Absolute scores on En--De are markedly lower than on the other two directions, reflecting the harder target language.
The direction of the effect is nevertheless unchanged.

\section{The Effect of Window Size}
\label{sec_window}

The window size $m$ is usually fixed once and then left alone. We vary it from 1 to 7 on En--Vi, training a separate adapter for each combination of system, window size and model. Figure~\ref{fig_window} plots both systems against $m$ for Qwen2.5 14B and 3B, and the margin between them for all five models.

The two systems respond to $m$ in opposite directions. Direct translation gets worse as the window grows. Qwen2.5 14B falls 4.50 COMET between $m{=}1$ and $m{=}7$, and the decline is monotone. Rewriting loses 0.48 over the same range. The other models show the same contrast on a smaller scale. Llama-3.2 1B is the exception, varying by no more than 0.8 under either system, which suggests that context length does not affect a model this weak.

The same pattern appears under BLEU. Between $m{=}1$ and $m{=}7$ Qwen2.5 14B falls from 31.28 to 23.81 under direct translation, a drop of 7.47, while rewriting falls by 1.25. For the three mid-sized models rewriting gains BLEU as the window grows, by between 0.92 and 1.62, while direct translation loses between 0.52 and 1.07. The decline under direct translation is therefore not an artefact of the neural metric. Full figures for both metrics are given in Appendix~\ref{sec:appendix_window}.

The margin between the two systems therefore varies with $m$ rather than staying constant. It grows from $+0.01$ to $+1.00$ for Qwen2.5 3B and from $-0.19$ to $+3.83$ for Qwen2.5 14B. At small windows the two systems are close. The difference appears once the window is long enough for direct translation to degrade.

What separates them is not how well they use that context. Direct translation has to find the last sentence of the window among the $m-1$ sentences before it and translate it in one step, and the more sentences there are, the harder that becomes. Rewriting is handed a candidate translation of that sentence before it starts, so the surrounding sentences are only background and they neither help nor hurt. We read this as the draft acting as an anchor, and the benefit of rewriting as not paying the cost of the window.

Two comparisons are possible and they give different pictures. Compared at the same window size, rewriting leads by as much as 3.83 COMET, but most of that gap is direct translation falling rather than rewriting rising. Compared at the window size that is best for each system, the difference is small. 
Under COMET rewriting is ahead for all five models, by 0.46 for Llama-3.2 3B and 0.22 for Qwen2.5 14B. Under BLEU the differences range from $-0.02$ to $+1.19$.
The advantage of rewriting is therefore not a higher ceiling but a result that does not depend on the choice of window size.

Rewriting requires a second decoding pass and makes $2n$ model calls where direct translation makes $n$. The draft for an entire document is produced in a single batch before rewriting begins, so the number of sequential steps is two regardless of document length.

This does not mean that sentence-level translation is close to sufficient. Document context is needed for phenomena such as pronoun resolution, lexical cohesion and ellipsis, and a sentence-level metric does not measure them \citep{voita19}. Our results apply to the sliding-window protocol, which is how document context is normally supplied to an LLM. Within that protocol, direct translation pays for the context in sentence-level adequacy and rewriting does not.

\begin{figure*}[t]
\centering
\begin{tikzpicture}
\begin{axis}[
  width=0.72\linewidth, height=4.9cm,
  ylabel={COMET},
  xmin=0.7, xmax=7.3, ymin=77.3, ymax=83.1,
  xtick={1,2,3,4,5,6,7},
  grid=major, grid style={dotted, gray!35},
  tick label style={font=\footnotesize},
  label style={font=\footnotesize},
]
\addplot[cRew, thick, mark=*, mark size=1.5pt] coordinates {
  (1,82.15)(2,82.56)(3,82.41)(4,82.37)(5,82.24)(6,82.07)(7,81.67)};
\addplot[cTrs, thick, dashed, mark=o, mark size=1.8pt] coordinates {
  (1,82.34)(2,82.15)(3,81.92)(4,80.76)(5,80.70)(6,79.73)(7,77.84)};
\addplot[cRew!55, thick, mark=square*, mark size=1.4pt] coordinates {
  (1,81.21)(2,81.18)(3,81.28)(4,81.20)(5,81.26)(6,81.20)(7,81.14)};
\addplot[cTrs!55, thick, dashed, mark=square, mark size=1.8pt] coordinates {
  (1,81.20)(2,81.06)(3,80.94)(4,80.61)(5,80.52)(6,80.26)(7,80.14)};
\end{axis}
\end{tikzpicture}

\begin{tikzpicture}
\begin{axis}[
  width=0.72\linewidth, height=4.9cm,
  xlabel={Window size $m$}, ylabel={BLEU},
  xmin=0.7, xmax=7.3, ymin=23.2, ymax=32.6,
  xtick={1,2,3,4,5,6,7},
  grid=major, grid style={dotted, gray!35},
  tick label style={font=\footnotesize},
  label style={font=\footnotesize},
  legend style={at={(0.5,-0.32)}, anchor=north, legend columns=4,
                draw=none, font=\footnotesize, column sep=1ex},
]
\addplot[cRew, thick, mark=*, mark size=1.5pt] coordinates {
  (1,31.05)(2,32.05)(3,31.59)(4,31.65)(5,31.34)(6,30.72)(7,29.80)};
\addlegendentry{14B, Rewrite}
\addplot[cTrs, thick, dashed, mark=o, mark size=1.8pt] coordinates {
  (1,31.28)(2,30.83)(3,30.14)(4,29.26)(5,27.98)(6,26.67)(7,23.81)};
\addlegendentry{14B, TransDoc}
\addplot[cRew!55, thick, mark=square*, mark size=1.4pt] coordinates {
  (1,27.60)(2,28.32)(3,28.51)(4,28.58)(5,28.64)(6,28.51)(7,28.52)};
\addlegendentry{3B, Rewrite}
\addplot[cTrs!55, thick, dashed, mark=square, mark size=1.8pt] coordinates {
  (1,27.63)(2,28.21)(3,28.07)(4,27.84)(5,27.41)(6,27.00)(7,26.56)};
\addlegendentry{3B, TransDoc}
\end{axis}
\end{tikzpicture}

\vspace{1.6em}
{\footnotesize
\setlength{\tabcolsep}{3.5pt}
\begin{tabular}{@{}lrrrrrrr@{}}
\toprule
 & \multicolumn{7}{c}{Window size $m$} \\
\cmidrule(l){2-8}
Model & 1 & 2 & 3 & 4 & 5 & 6 & 7 \\
\midrule
Llama 1B   &  0.51 & 0.33 & 0.01 & 0.26 & 0.48 & 0.64 & 0.48 \\
Llama 3B   &  0.34 & 0.46 & 0.58 & 0.95 & 0.81 & 1.12 & 1.11 \\
Qwen 1.5B  &  0.18 & 0.19 & 0.28 & 0.46 & 0.46 & 0.77 & 0.89 \\
Qwen 3B    &  0.01 & 0.12 & 0.34 & 0.59 & 0.74 & 0.94 & 1.00 \\
Qwen 14B   & $-$0.19 & 0.41 & 0.49 & 1.61 & 1.54 & 2.34 & 3.83 \\
\bottomrule
\end{tabular}}
\caption{\textbf{Top:} COMET and \textbf{middle:} BLEU against window size
on En--Vi. Rewriting is drawn solid in blue and direct translation dashed
in orange. The darker shade is Qwen2.5 14B and the lighter one Qwen2.5 3B.
Direct translation declines as the window grows under both metrics and
rewriting does not. \textbf{Bottom:} COMET margin of rewriting over direct
translation at each window size, all five models. Positive values favour
rewriting.}
\label{fig_window}
\end{figure*}

\section{Analysis}
\label{sec_analysis}

\subsection{Decomposing the Gain}
\label{sec_decomp}

The margin in Section~\ref{sec_window} might be attributed to the extra decoding pass that rewriting receives rather than to the context it sees. We can measure how much of the margin that pass accounts for.

At $m{=}1$ the rewrite has no context that the draft did not have, since both condition on the same single sentence. Whatever margin remains is what a second pass is worth on its own. Table~\ref{tab_decomp} reports it for all five models. Only Llama-3.2 1B, the weakest of the five, shows a significant margin, of $+0.51$. For the other four the difference is not significant, and for Qwen2.5 14B it is negative. The margin those models show at larger windows therefore cannot come from the extra pass, and the 3.83 COMET separating the two systems at $m{=}7$ is the result of smaller degradation, not of the extra pass.

The value of the second pass is not the same for every model. Ordering the five by the quality of their sentence-level translation, it falls at every step, from $+0.51$ for the weakest to $-0.19$ for the strongest. With five models, and with only the first of them significant, this is an ordering we observe rather than a correlation we estimate, and it is not separable from model scale or family.\footnote{Under BLEU the corresponding values are also small, between $-0.67$ and $+0.31$, and they do not order by model quality.}

The weakest model has damage in its draft that a second pass can repair with no new information. The others do not, and revisiting the draft gains nothing measurable. This places a boundary on the observation of \citet{huang2024} that self-correction without feedback fails: the failure appears once the model is competent enough to have little left to repair, and among the five models we evaluate only the 1B model sits on the other side of that point.\footnote{Our $m{=}1$ measurement is not a replication of that work, which studies prompted self-correction. Both systems here receive a format adapter, and adaptation can introduce information of its own.}
  \begin{table}[t]
\centering
\small
\begin{tabular}{@{}lrr@{}}
\toprule
Model & COMET at $m{=}1$ & $\Delta(1)$ \\
\midrule
Llama-3.2 1B & 76.22 & $+0.51$\textsuperscript{$\ast$} \\
Llama-3.2 3B & 79.48 & $+0.34$ \\
Qwen2.5 1.5B & 79.49 & $+0.18$ \\
Qwen2.5 3B   & 81.20 & $+0.01$ \\
Qwen2.5 14B  & 82.34 & $-0.19$ \\
\bottomrule
\end{tabular}
\caption{The margin of rewriting over direct translation at $m{=}1$, where
the rewrite has no context the draft did not have. Models are ordered by
the quality of their sentence-level translation. $^{*}$ marks a difference that is significant under paired bootstrap resampling ($p<0.05$), as in Table~\ref{tab_main}. No other difference in the table is significant.}
\label{tab_decomp}
\end{table}
\begin{table}[t]
\centering
\small
\begin{tabular}{@{}lrrrr@{}}
\toprule
 & \multicolumn{2}{c}{Qwen2.5 14B} & \multicolumn{2}{c}{Qwen2.5 3B} \\
\cmidrule(lr){2-3}\cmidrule(lr){4-5}
$m$ & unchanged & edited & unchanged & edited \\
\midrule
1 & 69.1\% &  4.2\% & 50.9\% &  8.6\% \\
2 & 26.9\% & 13.4\% & 32.8\% & 12.2\% \\
3 & 41.6\% & 10.7\% & 25.8\% & 14.5\% \\
4 & 30.2\% & 13.3\% & 20.6\% & 16.4\% \\
5 & 19.6\% & 17.2\% & 16.8\% & 18.2\% \\
6 & 14.7\% & 20.8\% & 15.6\% & 19.2\% \\
7 & 11.7\% & 24.0\% & 14.0\% & 20.5\% \\
\bottomrule
\end{tabular}

\caption{How far the rewritten output moves from the draft on En--Vi. \emph{unchanged} is the proportion of sentences left exactly as drafted, and \emph{edited} is the proportion of tokens changed, measured as length-normalised edit distance to the draft. The 14B column is not monotone between $m{=}2$ and $m{=}4$, while the 3B column falls at every step; we attribute this to variation between training runs of the sentence-level stage, which is retrained at each window size. $n = 4391$.}
\label{tab_edit}
\end{table}

  \begin{table*}[t]
\small
\begin{tabular}{@{}c l p{0.845\linewidth}@{}}
\toprule
\multicolumn{3}{@{}l}{\textbf{(a)} \emph{robots}, recurring in the next sentence} \\
\midrule
\multirow{3}{*}{$k$}
  & Source   & Taking it a step further, MIT's media lab is working on \textbf{robots} that can interact more like humans. \\
  & TransDoc & Đi xa hơn nữa, phòng thí nghiệm truyền thông của MIT đang làm việc với những \textbf{con robot} (`robot') có thể tương tác giống con người hơn. \\
  & Rewrite  & Cụ thể hơn, phòng truyền thông của MIT đang làm việc với những \textbf{robot} (`robot') có thể tương tác giống con người hơn. \\
\addlinespace
\multirow{3}{*}{$k{+}1$}
  & Source   & But what if \textbf{those robots} were able to interact based on the unique characteristics of a specific person based on the hundreds of thousands of pieces of content that person produces in their lifetime? \\
  & TransDoc & Nhưng nếu những \textbf{cái máy} (`machine') đó có thể tương tác dựa trên những đặc điểm riêng của một người cụ thể dựa trên hàng trăm nghìn mẩu nội dung mà người đó tạo ra trong suốt cuộc đời họ? \\
  & Rewrite  & Nhưng nếu những \textbf{robot} (`robot') đó có thể tương tác dựa trên những đặc điểm độc đáo của một người cụ thể dựa trên hàng trăm nghìn mẩu nội dung mà người đó tạo ra trong đời? \\
\midrule
\multicolumn{3}{@{}l}{\textbf{(b)} \emph{products of nature}, recurring two sentences later} \\
\midrule
\multirow{3}{*}{$k$}
  & Source   & You can't patent \textbf{products of nature} — the air, the water, minerals, elements of the periodic table. \\
  & TransDoc & Bạn không thể cấp bằng sáng chế cho sản phẩm của \textbf{thiên nhiên} (`nature') — không khí, nước, khoáng chất, các nguyên tố trong bảng tuần hoàn. \\
  & Rewrite  & Bạn không thể cấp bằng sáng chế cho các sản phẩm của \textbf{tự nhiên} (`nature') — không khí, nước, khoáng chất, các nguyên tố trong bảng tuần hoàn. \\
\addlinespace
\multirow{3}{*}{$k{+}2$}
  & Source   & It seemed to us that DNA, the most fundamental structure of life, that codes for the production of all of our proteins, is both \textbf{a product of nature} and a law of nature, regardless of whether it's in our bodies or sitting in the bottom of a test tube. \\
  & TransDoc & Theo chúng tôi, DNA, cấu trúc cơ bản nhất của sự sống, mã hoá cho sự sản xuất tất cả các protein của chúng ta, là cả sản phẩm và quy luật của \textbf{tự nhiên} (`nature'), bất kể nó có trong cơ thể chúng ta hay ở đáy của một ống nghiệm. \\
\addlinespace[-0.2ex]
  & Rewrite  & Theo chúng tôi, DNA, cấu trúc cơ bản nhất của sự sống, mã hoá cho sự sản xuất tất cả protein của chúng ta, là cả một sản phẩm của \textbf{tự nhiên} (`nature') và quy luật của tự nhiên, bất kể nó có trong cơ thể chúng ta hay đang ở trong một ống nghiệm. \\
\bottomrule
\end{tabular}
\caption{Two windows from Qwen2.5 14B at $m{=}7$ on En--Vi in which the
two systems render a recurring source term differently. Sentences are
indexed by their position $k$ in the document, so the second occurrence
in (a) is the next sentence and in (b) two sentences later. Every
sentence shown is scored, each as the final sentence of its own window.
Output is detokenised; the term and its renderings are in bold.}
\label{tab_examples}
\end{table*}
\subsection{What Rewriting Changes}
\label{sec_edit}

Rewriting scores the same at every window size, which could mean it does
very little. If the rewrite mostly returns the draft unchanged, its
stability across $m$ would say nothing about context and everything about
inaction. We therefore measure how far the rewritten output moves from the
draft it was given.

Table~\ref{tab_edit} reports this for Qwen2.5 14B and 3B on En--Vi. At
$m{=}1$ the rewrite is close to inaction for 14B, leaving 69.1\% of
sentences exactly as drafted and changing 4.2\% of tokens. The margins at
that window size are correspondingly near zero, $-0.19$ for 14B and
$+0.01$ for 3B (Section~\ref{sec_decomp}). The amount of editing then
rises with the window, and by $m{=}7$ only 11.7\% of sentences are
untouched and 24.0\% of tokens have changed. Qwen2.5 3B shows the same
rise, from 8.6\% of tokens at $m{=}1$ to 20.5\% at $m{=}7$, and does so at
every step. Under both models the output also grows slightly longer than
the draft, by about 5\% from $m{=}2$ onward.

The two models differ in how strongly their editing responds to the
window. Between $m{=}1$ and $m{=}7$ the token edit rate rises by a factor
of 5.7 for 14B and 2.4 for 3B, while the margin over direct translation
reaches 3.83 and 1.00 COMET respectively. At $m{=}1$ the ordering is
reversed, with 3B editing twice as much as 14B, which matches the larger
margin 3B shows in Table~\ref{tab_decomp}. With two models this is an
observation rather than a trend, but the model whose editing responds more
to context is also the one that gains more from it.

The aggregate margin conceals a large amount of movement in both
directions. At $m{=}4$ rewriting improves 48.4\% of segments and degrades
38.9\%, with the two systems producing identical output on the remaining
12.7\%. At $m{=}7$ it improves 59.6\%, degrades 32.3\%, and agrees on
8.1\%. Even where the margin is largest, close to a third of segments come
out worse than direct translation produced them. The ratio shifts with the
window because direct translation is weaker at $m{=}7$, which leaves more
room for the rewrite to improve on it. What Section~\ref{sec_window}
reports as a gain is therefore the net of two large opposing effects
rather than a uniform improvement, which is the behaviour
\citet{raunak2023} describe as over-editing.

The model therefore does use the additional context, and it uses it to make progressively larger changes. Its COMET score does not move while it does so, whereas direct translation given the same context loses 4.50 points. The edits are not improvements in sentence-level adequacy relative to the draft, but they are not damage either. A sentence-level metric records 24\% of tokens changing at $m{=}7$ as a difference of 0.67 from the draft.

\subsection{Examples}
\label{sec_examples}
Word choice has long been a difficulty in English--Vietnamese translation \citep{vu2013}; across sentences it also becomes a question of consistency. COMET compares each sentence with its own reference, so whether a term is rendered the same way in two sentences of a window is invisible to it by construction. Table~\ref{tab_examples} gives two cases from Qwen2.5 14B at $m{=}7$. Every sentence shown is itself scored, having been produced as the final sentence of its own window. The cases are illustrative and we draw no quantitative conclusion from them.

In the first, \emph{robots} occurs in two consecutive sentences. Direct
translation renders it \emph{con robot} and then \emph{cái máy},
`machine', which loses the referent, while rewriting uses \emph{robot} in
both. In the second, direct translation renders \emph{products of nature}
as \emph{thiên nhiên} and then, where the phrase recurs two sentences
later, as \emph{tự nhiên}, while rewriting uses \emph{tự nhiên} in both.
  \emph{Thiên nhiên} and \emph{tự nhiên} both translate as `nature'; the inconsistency lies in the choice of word, not in its meaning.
On that second sentence the two systems are within 0.001 COMET, 0.8350
against 0.8358, so nothing in the score reflects the difference. This is
the kind of change that Section~\ref{sec_edit} finds rewriting making in
growing quantity as the window widens.

\section{Related Work}
\label{sec_related}

Document-level translation with LLMs has been approached by prompting with
the full document \citep{wang2023, cui2024}, by keeping earlier segments
in a multi-turn conversation \citep{hu2025}, by fine-tuning on
document-level data \citep{wu2024}, and by selecting which context to
supply according to discourse structure \citep{pham2026}. Rather than raw
context, additional knowledge can also be supplied to the model explicitly
\citep{he-etal-2024-exploring, tran2025}. 
Where the context window or the reliability of the output format is a constraint, a
sliding window over consecutive sentences is the usual compromise
\citep{zhang20, vu2024}, and it is the setting we study.
\citet{peng-etal-2025-investigating} report that document-level
translation quality falls as the input grows longer, with sentence-level
baselines remaining competitive, and \citet{liu2024lost} show that LLMs make
poor use of information placed in the middle of a long input. Our results
reproduce the first effect for instruction-tuned LLMs under a sliding
window.

A second line of work revises an existing translation rather than
producing one directly. \citet{chen2024} apply refinement iteratively,
\citet{feng2025} elicit an explicit error analysis before editing, and
\citet{dong2025} fine-tune on both sentence-level and document-level
intermediate translations. Closest to our setting is \citet{koneru2024},
who fine-tune an LLM to post-edit the output of a separate NMT system at the document level, using human corrections as it proceeds. In their design the editor is much larger than the system that produced the draft, so the improvement they report combines the effect of the post-editing formulation with the effect of a stronger model. We take the draft from the same model that revises it, and report the matched comparison against direct translation at every window size, which is what allows the two to be separated.

Whether a model can improve its own output without external feedback has
mostly been studied outside translation, and the evidence is mixed.
\citet{huang2024} find that it does not help for reasoning, while
\citet{tie2025can} report gains on reasoning benchmarks under
several strategies. We measure the same quantity for translation at $m{=}1$, where it is close to zero for the more capable models and positive only for the weakest.

\section{Conclusion}

We compared direct translation and rewriting as a function of the amount of context supplied. Direct translation degrades as the window grows, by 4.50 COMET and 7.47 BLEU for the strongest model we evaluate, while rewriting loses little. At a window of one sentence, where the rewrite has nothing the draft did not, the margin between them is negligible or negative, so rewriting's advantage at larger windows comes from degrading less as context grows, not from the extra decoding pass.

Two consequences follow for practice. The window is not free, and at the conventional size of four sentences it already costs the strongest model 1.58 COMET relative to sentence-level translation, 82.34 against 80.76; under rewriting the choice barely matters, which removes a parameter that would otherwise have to be set for each model and each language pair. A second pass on its own is a different matter. For every model but the weakest, revising a draft with nothing new to go on yields no measurable gain, and for the largest it costs a little.

\section*{Limitations}

We list the main limitations here; Appendix~\ref{app_limitations} gives
the detail.

\begin{itemize}
\setlength{\itemsep}{0pt}
\setlength{\parskip}{0pt}
\setlength{\topsep}{2pt}
\item We vary the window size for one language pair only. The three-pair comparison is at $m=4$.
\item Only the final sentence of each window is scored. We measure neither the other $m-1$ outputs the model produces, nor following context, nor target-side context.
\item Both systems receive a format-alignment adapter. Behaviour under prompting alone may differ.
\item Our metrics score sentences in isolation. An LLM-as-judge comparison we attempted was not stable and is not reported.
\end{itemize}

\bibliography{custom}

\begin{thebibliography}{31}
\providecommand{\natexlab}[1]{#1}

\bibitem[{Chen et~al.(2024)Chen, Guo, Haddow, and Heafield}]{chen2024}
Pinzhen Chen, Zhicheng Guo, Barry Haddow, and Kenneth Heafield. 2024.
\newblock \href {https://aclanthology.org/2024.eamt-1.17/} {Iterative
  translation refinement with large language models}.
\newblock In \emph{Proceedings of the 25th Annual Conference of the European
  Association for Machine Translation (Volume 1)}, pages 181--190, Sheffield,
  UK. European Association for Machine Translation (EAMT).

\bibitem[{Cui et~al.(2024)Cui, Du, Zhu, and Xiong}]{cui2024}
Menglong Cui, Jiangcun Du, Shaolin Zhu, and Deyi Xiong. 2024.
\newblock \href {https://doi.org/10.18653/v1/2024.findings-acl.646}
  {Efficiently exploring large language models for document-level machine
  translation with in-context learning}.
\newblock In \emph{Findings of the Association for Computational Linguistics:
  ACL 2024}, pages 10885--10897, Bangkok, Thailand. Association for
  Computational Linguistics.

\bibitem[{Dong et~al.(2025)Dong, Lyu, Li, Wei, Zhang, Tao, and Yang}]{dong2025}
Yichen Dong, Xinglin Lyu, Junhui Li, Daimeng Wei, Min Zhang, Shimin Tao, and
  Hao Yang. 2025.
\newblock \href {https://doi.org/10.18653/v1/2025.acl-long.726} {Two
  intermediate translations are better than one: Fine-tuning {LLM}s for
  document-level translation refinement}.
\newblock In \emph{Proceedings of the 63rd Annual Meeting of the Association
  for Computational Linguistics (Volume 1: Long Papers)}, pages 14917--14933,
  Vienna, Austria. Association for Computational Linguistics.

\bibitem[{Feng et~al.(2025)Feng, Zhang, Li, Wu, Liao, Liu, Lang, Feng, Wu, and
  Liu}]{feng2025}
Zhaopeng Feng, Yan Zhang, Hao Li, Bei Wu, Jiayu Liao, Wenqiang Liu, Jun Lang,
  Yang Feng, Jian Wu, and Zuozhu Liu. 2025.
\newblock \href {https://doi.org/10.18653/v1/2025.findings-naacl.218}
  {{TE}a{R}: Improving {LLM}-based machine translation with systematic
  self-refinement}.
\newblock In \emph{Findings of the Association for Computational Linguistics:
  NAACL 2025}, pages 3922--3938, Albuquerque, New Mexico. Association for
  Computational Linguistics.

\bibitem[{Freitag et~al.(2022)Freitag, Rei, Mathur, Lo, Stewart, Avramidis,
  Kocmi, Foster, Lavie, and Martins}]{freitag2022}
Markus Freitag, Ricardo Rei, Nitika Mathur, Chi-kiu Lo, Craig Stewart,
  Eleftherios Avramidis, Tom Kocmi, George Foster, Alon Lavie, and Andr{\'e}
  F.~T. Martins. 2022.
\newblock \href {https://aclanthology.org/2022.wmt-1.2} {Results of {WMT}22
  metrics shared task: Stop using {BLEU} {--} neural metrics are better and
  more robust}.
\newblock In \emph{Proceedings of the Seventh Conference on Machine Translation
  (WMT)}, pages 46--68, Abu Dhabi, United Arab Emirates (Hybrid). Association
  for Computational Linguistics.

\bibitem[{Grattafiori et~al.(2024)Grattafiori, Dubey, Jauhri, Pandey, Kadian,
  Al-Dahle, Letman, Mathur, Schelten, Vaughan et~al.}]{grattafiori2024llama}
Aaron Grattafiori, Abhimanyu Dubey, Abhinav Jauhri, Abhinav Pandey, Abhishek
  Kadian, Ahmad Al-Dahle, Aiesha Letman, Akhil Mathur, Alan Schelten, Alex
  Vaughan, et~al. 2024.
\newblock The llama 3 herd of models.
\newblock \emph{arXiv preprint arXiv:2407.21783}.

\bibitem[{He et~al.(2024)He, Liang, Jiao, Zhang, Yang, Wang, Tu, Shi, and
  Wang}]{he-etal-2024-exploring}
Zhiwei He, Tian Liang, Wenxiang Jiao, Zhuosheng Zhang, Yujiu Yang, Rui Wang,
  Zhaopeng Tu, Shuming Shi, and Xing Wang. 2024.
\newblock \href {https://doi.org/10.1162/tacl_a_00642} {Exploring human-like
  translation strategy with large language models}.
\newblock \emph{Transactions of the Association for Computational Linguistics},
  12:229--246.

\bibitem[{Hu et~al.(2022)Hu, Shen, Wallis, Allen{-}Zhu, Li, Wang, Wang, and
  Chen}]{hu22}
Edward~J. Hu, Yelong Shen, Phillip Wallis, Zeyuan Allen{-}Zhu, Yuanzhi Li,
  Shean Wang, Lu~Wang, and Weizhu Chen. 2022.
\newblock \href {https://openreview.net/forum?id=nZeVKeeFYf9} {Lora: Low-rank
  adaptation of large language models}.
\newblock In \emph{The Tenth International Conference on Learning
  Representations, {ICLR} 2022, Virtual Event, April 25-29, 2022}.
  OpenReview.net.

\bibitem[{Hu et~al.(2025)Hu, Vamvas, and Sennrich}]{hu2025}
Hanxu Hu, Jannis Vamvas, and Rico Sennrich. 2025.
\newblock \href {https://doi.org/10.18653/v1/2025.findings-emnlp.1289}
  {Source-primed multi-turn conversation helps large language models translate
  documents}.
\newblock In \emph{Findings of the Association for Computational Linguistics:
  EMNLP 2025}, pages 23702--23712, Suzhou, China. Association for Computational
  Linguistics.

\bibitem[{Huang et~al.(2024)Huang, Chen, Mishra, Zheng, Yu, Song, and
  Zhou}]{huang2024}
Jie Huang, Xinyun Chen, Swaroop Mishra, Huaixiu~Steven Zheng, Adams~Wei Yu,
  Xinying Song, and Denny Zhou. 2024.
\newblock \href {https://openreview.net/forum?id=IkmD3fKBPQ} {Large language
  models cannot self-correct reasoning yet}.
\newblock In \emph{The Twelfth International Conference on Learning
  Representations, {ICLR} 2024, Vienna, Austria, May 7-11, 2024}.
  OpenReview.net.

\bibitem[{Koehn(2004)}]{koehn2004}
Philipp Koehn. 2004.
\newblock \href {https://aclanthology.org/W04-3250} {Statistical significance
  tests for machine translation evaluation}.
\newblock In \emph{Proceedings of the 2004 Conference on Empirical Methods in
  Natural Language Processing}, pages 388--395, Barcelona, Spain. Association
  for Computational Linguistics.

\bibitem[{Koneru et~al.(2024)Koneru, Exel, Huck, and Niehues}]{koneru2024}
Sai Koneru, Miriam Exel, Matthias Huck, and Jan Niehues. 2024.
\newblock \href {https://doi.org/10.18653/v1/2024.naacl-long.148} {Contextual
  refinement of translations: Large language models for sentence and
  document-level post-editing}.
\newblock In \emph{Proceedings of the 2024 Conference of the North American
  Chapter of the Association for Computational Linguistics: Human Language
  Technologies (Volume 1: Long Papers)}, pages 2711--2725, Mexico City, Mexico.
  Association for Computational Linguistics.

\bibitem[{Li et~al.(2024)Li, Cai, Qu, Cui, Kamigaito, Liu, and
  Watanabe}]{li2024crosslingual}
Huayang Li, Deng Cai, Zhi Qu, Qu~Cui, Hidetaka Kamigaito, Lemao Liu, and Taro
  Watanabe. 2024.
\newblock \href {https://doi.org/10.18653/v1/2024.findings-emnlp.383}
  {Cross-lingual contextualized phrase retrieval}.
\newblock In \emph{Findings of the Association for Computational Linguistics:
  EMNLP 2024}, pages 6562--6576, Miami, Florida, USA. Association for
  Computational Linguistics.

\bibitem[{Liu et~al.(2024)Liu, Lin, Hewitt, Paranjape, Bevilacqua, Petroni, and
  Liang}]{liu2024lost}
Nelson~F. Liu, Kevin Lin, John Hewitt, Ashwin Paranjape, Michele Bevilacqua,
  Fabio Petroni, and Percy Liang. 2024.
\newblock \href {https://doi.org/10.1162/tacl_a_00638} {Lost in the middle: How
  language models use long contexts}.
\newblock \emph{Transactions of the Association for Computational Linguistics},
  12:157--173.

\bibitem[{Maruf et~al.(2019)Maruf, Martins, and Haffari}]{maruf2019}
Sameen Maruf, Andr{\'e} F.~T. Martins, and Gholamreza Haffari. 2019.
\newblock \href {https://doi.org/10.18653/v1/N19-1313} {Selective attention for
  context-aware neural machine translation}.
\newblock In \emph{Proceedings of the 2019 Conference of the North {A}merican
  Chapter of the Association for Computational Linguistics: Human Language
  Technologies, Volume 1 (Long and Short Papers)}, pages 3092--3102,
  Minneapolis, Minnesota. Association for Computational Linguistics.

\bibitem[{Peng et~al.(2025)Peng, Bawden, and
  Yvon}]{peng-etal-2025-investigating}
Ziqian Peng, Rachel Bawden, and Fran{\c{c}}ois Yvon. 2025.
\newblock \href {https://aclanthology.org/2025.mtsummit-1.3/} {Investigating
  length issues in document-level machine translation}.
\newblock In \emph{Proceedings of Machine Translation Summit XX: Volume 1},
  pages 4--23, Geneva, Switzerland. European Association for Machine
  Translation.

\bibitem[{Pham et~al.(2026)Pham, Wang, Liao, and Vu}]{pham2026}
Viet~Thanh Pham, Minghan Wang, Hao-Han Liao, and Thuy-Trang Vu. 2026.
\newblock \href {https://doi.org/10.18653/v1/2026.eacl-long.75} {Discourse
  graph guided document translation with large language models}.
\newblock In \emph{Proceedings of the 19th Conference of the {E}uropean Chapter
  of the {A}ssociation for {C}omputational {L}inguistics (Volume 1: Long
  Papers)}, pages 1607--1627, Rabat, Morocco. Association for Computational
  Linguistics.

\bibitem[{Post(2018)}]{post2018}
Matt Post. 2018.
\newblock \href {https://www.aclweb.org/anthology/W18-6319} {A call for clarity
  in reporting {BLEU} scores}.
\newblock In \emph{Proceedings of the Third Conference on Machine Translation:
  Research Papers}, pages 186--191, Belgium, Brussels. Association for
  Computational Linguistics.

\bibitem[{Qi et~al.(2018)Qi, Sachan, Felix, Padmanabhan, and Neubig}]{qi2018}
Ye~Qi, Devendra Sachan, Matthieu Felix, Sarguna Padmanabhan, and Graham Neubig.
  2018.
\newblock \href {https://doi.org/10.18653/v1/N18-2084} {When and why are
  pre-trained word embeddings useful for neural machine translation?}
\newblock In \emph{Proceedings of the 2018 Conference of the North {A}merican
  Chapter of the Association for Computational Linguistics: Human Language
  Technologies, Volume 2 (Short Papers)}, pages 529--535, New Orleans,
  Louisiana. Association for Computational Linguistics.

\bibitem[{{Qwen Team} et~al.(2025){Qwen Team}, Yang, Yang, Zhang, Hui, Zheng,
  Yu, Li, Liu, Huang, Wei, Lin, Yang, Tu, Zhang, Yang, Yang, Zhou, Lin, Dang,
  Lu, Bao, Yang, Yu, Li, Xue, Zhang, Zhu, Men, Lin, Li, Tang, Xia, Ren, Ren,
  Fan, Su, Zhang, Wan, Liu, Cui, Zhang, and
  Qiu}]{qwen2025qwen25technicalreport}
{Qwen Team}, An~Yang, Baosong Yang, Beichen Zhang, Binyuan Hui, Bo~Zheng, Bowen
  Yu, Chengyuan Li, Dayiheng Liu, Fei Huang, Haoran Wei, Huan Lin, Jian Yang,
  Jianhong Tu, Jianwei Zhang, Jianxin Yang, Jiaxi Yang, Jingren Zhou, Junyang
  Lin, and 24 others. 2025.
\newblock \href {https://arxiv.org/abs/2412.15115} {Qwen2.5 technical report}.
\newblock \emph{Preprint}, arXiv:2412.15115.

\bibitem[{Raunak et~al.(2023)Raunak, Sharaf, Wang, Awadalla, and
  Menezes}]{raunak2023}
Vikas Raunak, Amr Sharaf, Yiren Wang, Hany Awadalla, and Arul Menezes. 2023.
\newblock \href {https://doi.org/10.18653/v1/2023.findings-emnlp.804}
  {Leveraging {GPT}-4 for automatic translation post-editing}.
\newblock In \emph{Findings of the Association for Computational Linguistics:
  EMNLP 2023}, pages 12009--12024, Singapore. Association for Computational
  Linguistics.

\bibitem[{Rei et~al.(2022)Rei, C.~de Souza, Alves, Zerva, Farinha, Glushkova,
  Lavie, Coheur, and Martins}]{rei-etal-2022-comet}
Ricardo Rei, Jos{\'e}~G. C.~de Souza, Duarte Alves, Chrysoula Zerva, Ana~C
  Farinha, Taisiya Glushkova, Alon Lavie, Luisa Coheur, and Andr{\'e} F.~T.
  Martins. 2022.
\newblock \href {https://aclanthology.org/2022.wmt-1.52/} {{COMET}-22:
  Unbabel-{IST} 2022 submission for the metrics shared task}.
\newblock In \emph{Proceedings of the Seventh Conference on Machine Translation
  (WMT)}, pages 578--585, Abu Dhabi, United Arab Emirates (Hybrid). Association
  for Computational Linguistics.

\bibitem[{Tie et~al.(2025)Tie, Yuan, Zhao, Hu, Gu, Zhang, Zhang, Wu, Tu, Jin
  et~al.}]{tie2025can}
Guiyao Tie, Zenghui Yuan, Zeli Zhao, Chaoran Hu, Tianhe Gu, Ruihang Zhang,
  Sizhe Zhang, Junran Wu, Xiaoyue Tu, Ming Jin, et~al. 2025.
\newblock Can llms correct themselves? a benchmark of self-correction in llms.
\newblock \emph{Advances in Neural Information Processing Systems}, 38.

\bibitem[{Tran et~al.(2025)Tran, Vu, Tanaka, and Utiyama}]{tran2025}
Van-Hien Tran, Huy~Hien Vu, Hideki Tanaka, and Masao Utiyama. 2025.
\newblock \href {https://doi.org/10.18653/v1/2025.gebnlp-1.17} {Can explicit
  gender information improve zero-shot machine translation?}
\newblock In \emph{Proceedings of the 6th Workshop on Gender Bias in Natural
  Language Processing ({G}e{BNLP})}, pages 171--181, Vienna, Austria.
  Association for Computational Linguistics.

\bibitem[{Voita et~al.(2019)Voita, Sennrich, and Titov}]{voita19}
Elena Voita, Rico Sennrich, and Ivan Titov. 2019.
\newblock \href {https://doi.org/10.18653/v1/P19-1116} {When a good translation
  is wrong in context: Context-aware machine translation improves on deixis,
  ellipsis, and lexical cohesion}.
\newblock In \emph{Proceedings of the 57th Annual Meeting of the Association
  for Computational Linguistics}, pages 1198--1212, Florence, Italy.
  Association for Computational Linguistics.

\bibitem[{Vu et~al.(2024)Vu, Kamigaito, and Watanabe}]{vu2024}
Huy~Hien Vu, Hidetaka Kamigaito, and Taro Watanabe. 2024.
\newblock \href {https://doi.org/10.1162/tacl_a_00677} {Context-aware machine
  translation with source coreference explanation}.
\newblock \emph{Transactions of the Association for Computational Linguistics},
  12:856--874.

\bibitem[{Vu~Huy et~al.(2013)Vu~Huy, Nguyen, Nguyen, and Nguyen}]{vu2013}
Hien Vu~Huy, Phuong-Thai Nguyen, Tung-Lam Nguyen, and M.L Nguyen. 2013.
\newblock \href {https://aclanthology.org/I13-1143/} {Bootstrapping
  phrase-based statistical machine translation via {WSD} integration}.
\newblock In \emph{Proceedings of the Sixth International Joint Conference on
  Natural Language Processing}, pages 1042--1046, Nagoya, Japan. Asian
  Federation of Natural Language Processing.

\bibitem[{Wang et~al.(2023)Wang, Lyu, Ji, Zhang, Yu, Shi, and Tu}]{wang2023}
Longyue Wang, Chenyang Lyu, Tianbo Ji, Zhirui Zhang, Dian Yu, Shuming Shi, and
  Zhaopeng Tu. 2023.
\newblock \href {https://doi.org/10.18653/v1/2023.emnlp-main.1036}
  {Document-level machine translation with large language models}.
\newblock In \emph{Proceedings of the 2023 Conference on Empirical Methods in
  Natural Language Processing}, pages 16646--16661, Singapore. Association for
  Computational Linguistics.

\bibitem[{Wu et~al.(2024)Wu, Vu, Qu, Foster, and Haffari}]{wu2024}
Minghao Wu, Thuy-Trang Vu, Lizhen Qu, George Foster, and Gholamreza Haffari.
  2024.
\newblock \href {https://arxiv.org/abs/2401.06468v2} {Adapting large language
  models for document-level machine translation}.
\newblock \emph{arXiv preprint arXiv:2401.06468v2}.
\newblock Version 2.

\bibitem[{Zhang et~al.(2020)Zhang, Chen, Ge, and Fan}]{zhang20}
Pei Zhang, Boxing Chen, Niyu Ge, and Kai Fan. 2020.
\newblock \href {https://doi.org/10.18653/v1/2020.emnlp-main.81} {Long-short
  term masking transformer: {A} simple but effective baseline for
  document-level neural machine translation}.
\newblock In \emph{Proceedings of the 2020 Conference on Empirical Methods in
  Natural Language Processing, {EMNLP} 2020, Online, November 16-20, 2020},
  pages 1081--1087. Association for Computational Linguistics.

\bibitem[{Zheng et~al.(2024)Zheng, Zhang, Zhang, Ye, Luo, Feng, and
  Ma}]{zheng2024llamafactory}
Yaowei Zheng, Richong Zhang, Junhao Zhang, Yanhan Ye, Zheyan Luo, Zhangchi
  Feng, and Yongqiang Ma. 2024.
\newblock \href {http://arxiv.org/abs/2403.13372} {Llamafactory: Unified
  efficient fine-tuning of 100+ language models}.
\newblock In \emph{Proceedings of the 62nd Annual Meeting of the Association
  for Computational Linguistics (Volume 3: System Demonstrations)}, Bangkok,
  Thailand. Association for Computational Linguistics.

\end{thebibliography}

\appendix
\section{Format Alignment Details}
\label{sec:appendix_format}
All adapters are trained with identical settings: LoRA of rank $8$ applied to all linear layers, a maximum sequence length of $2{,}048$ tokens, a learning rate of $1\!\times\!10^{-4}$ with a cosine schedule and a warmup ratio of $0.1$, an effective batch size of $8$ (batch size $1$ with $8$ gradient accumulation steps), and $4$ epochs in \texttt{bf16}. We hold out $5\%$ of the validation split, evaluate every $20$ steps, and keep the model with the best held-out loss. All runs use seed $42$. Training uses LLaMA-Factory \citep{zheng2024llamafactory} on 8$\times$A100 GPU (80GB). At inference we decode greedily with a maximum of $2{,}048$ new tokens.

\section{Prompt Templates}
\label{sec:appendix_prompts}

The templates for sentence-level translation, TransDoc and Rewrite are shown in Figures~\ref{fig:prompt_sent_template}, \ref{fig:prompt_doc_template} and \ref{fig:prompt_rr_template} respectively.

\begin{figure*}
\begin{tcolorbox}[colback=gray!5, colframe=gray!50, boxrule=0.3pt, arc=2pt, left=6pt, right=6pt, top=6pt, bottom=6pt]
\fontfamily{pcr}\selectfont
\justifying
You are a knowledgeable translator. Your task is to faithfully translate the following text from \$\{SRC\} to \$\{TGT\}, without changing its meaning.\\
- Do not add, omit, or alter any information.\\
- Output only the final translation in \$\{TGT\}. Do not include any explanation.

Input (\$\{SRC\}):
\$\{SRC TEXT\}

Output (\$\{TGT\}):
\end{tcolorbox}

\caption{\label{fig:prompt_sent_template}Prompt template used for sentence-level translation.}

\end{figure*}

\begin{figure*}
\begin{tcolorbox}[colback=gray!5, colframe=gray!50, boxrule=0.3pt, arc=2pt, left=6pt, right=6pt, top=6pt, bottom=6pt]
\fontfamily{pcr}\selectfont
\justifying
You are a knowledgeable translator. Your task is to faithfully translate the following text from \$\{SRC\} to \$\{TGT\}, ensuring both accuracy and fluency.\\
- The input contains multiple sentences, each starting with a label such as "Sentence 1:", "Sentence 2:", and so on.\\
- You must preserve the number and order of the sentences in your output.\\
- Your output should include each translated sentence with its original label ("Sentence 1:", "Sentence 2:", etc.), forming a coherent and natural paragraph.\\
- Ensure no information is omitted or altered, and that all sentences are complete, fluent, and cohesive.\\
- Output only the translated paragraph in \$\{TGT\}. Do not include any explanation or commentary.

Input (\$\{SRC\}):  
\$\{SRC TEXT\}

Output (\$\{TGT\}):
\end{tcolorbox}

\caption{\label{fig:prompt_doc_template}Prompt template used for \textbf{TransDoc}.}
\end{figure*}

\begin{figure*}
\begin{tcolorbox}[colback=gray!5, colframe=gray!50, boxrule=0.3pt, arc=2pt, left=6pt, right=6pt, top=6pt, bottom=6pt]
\fontfamily{pcr}\selectfont
\justifying
You are a professional translator and editor. Your task is to rewrite the following sentence-level translations into a fluent and natural paragraph in \$\{TGT\}, while preserving the structure and meaning of the original source.\\
- The input contains multiple sentences, each starting with a label such as "Sentence 1:", "Sentence 2:", and so on.\\
- You must preserve the number and order of the sentences in your output.\\
- Your output should include each rewritten sentence with its original label ("Sentence 1:", "Sentence 2:", etc.), forming a coherent paragraph.\\
- Improve grammar, fluency, and cohesion for each sentence while keeping its meaning unchanged. If a sentence is already fluent and accurate, reproduce it exactly as is.\\
- Ensure no information is omitted or altered, and that all sentences are complete.\\
- Output only the rewritten paragraph in \$\{TGT\}. Do not include any explanation or commentary.

Source Paragraph in \$\{SRC\}:
\$\{SRC TEXT\}

Sentence-Level Translations in \$\{TGT\}:
\$\{TRANSLATED TEXT\}
\end{tcolorbox}

\caption{\label{fig:prompt_rr_template} Prompt template used for \textbf{Rewrite}.}
\end{figure*}

\section{Full Results by Window Size}
\label{sec:appendix_window}
Tables~\ref{tab_appendix_comet} and~\ref{tab_appendix_bleu} give COMET and
BLEU on En--Vi at every window size for all five models. Figure~\ref{fig_window} plots the two largest models and reports the margins between the two systems.

\begin{table*}[t]
\centering
\small
\begin{tabular}{@{}llrrrrrrr@{}}
\toprule
Model & System & $m{=}1$ & 2 & 3 & 4 & 5 & 6 & 7 \\
\midrule
\multirow{2}{*}{Llama-3.2 1B} & TransDoc & 76.22 & 76.49 & 76.80 & 76.57 & 76.14 & 76.00 & 76.00 \\
                              & Rewrite  & 76.73 & 76.82 & 76.81 & 76.83 & 76.62 & 76.64 & 76.48 \\
\midrule
\multirow{2}{*}{Llama-3.2 3B} & TransDoc & 79.48 & 79.44 & 79.33 & 78.99 & 79.06 & 78.58 & 78.06 \\
                              & Rewrite  & 79.82 & 79.90 & 79.91 & 79.94 & 79.87 & 79.70 & 79.17 \\
\midrule
\multirow{2}{*}{Qwen2.5 1.5B} & TransDoc & 79.49 & 79.42 & 79.23 & 79.02 & 78.95 & 78.68 & 78.36 \\
                              & Rewrite  & 79.67 & 79.61 & 79.51 & 79.48 & 79.41 & 79.45 & 79.25 \\
\midrule
\multirow{2}{*}{Qwen2.5 3B}   & TransDoc & 81.20 & 81.06 & 80.94 & 80.61 & 80.52 & 80.26 & 80.14 \\
                              & Rewrite  & 81.21 & 81.18 & 81.28 & 81.20 & 81.26 & 81.20 & 81.14 \\
\midrule
\multirow{2}{*}{Qwen2.5 14B}  & TransDoc & 82.34 & 82.15 & 81.92 & 80.76 & 80.70 & 79.73 & 77.84 \\
                              & Rewrite  & 82.15 & 82.56 & 82.41 & 82.37 & 82.24 & 82.07 & 81.67 \\
\bottomrule
\end{tabular}
\caption{COMET on En--Vi at every window size. Figure~\ref{fig_window}
plots the two largest models and reports the margins.}
\label{tab_appendix_comet}
\end{table*}

\begin{table*}[t]
\centering
\small
\begin{tabular}{@{}llrrrrrrr@{}}
\toprule
Model & System & $m{=}1$ & 2 & 3 & 4 & 5 & 6 & 7 \\
\midrule
\multirow{2}{*}{Llama-3.2 1B} & TransDoc & 20.19 & 20.82 & 21.25 & 20.98 & 20.54 & 20.37 & 20.41 \\
                              & Rewrite  & 20.50 & 20.61 & 20.83 & 21.17 & 21.19 & 21.23 & 21.03 \\
\midrule
\multirow{2}{*}{Llama-3.2 3B} & TransDoc & 24.67 & 25.46 & 25.32 & 25.37 & 25.04 & 24.33 & 23.79 \\
                              & Rewrite  & 24.70 & 25.75 & 26.28 & 26.65 & 26.60 & 26.62 & 26.32 \\
\midrule
\multirow{2}{*}{Qwen2.5 1.5B} & TransDoc & 25.36 & 25.78 & 25.78 & 25.70 & 25.48 & 25.22 & 24.84 \\
                              & Rewrite  & 24.69 & 25.74 & 26.23 & 26.35 & 26.42 & 26.32 & 26.03 \\
\midrule
\multirow{2}{*}{Qwen2.5 3B}   & TransDoc & 27.63 & 28.21 & 28.07 & 27.84 & 27.41 & 27.00 & 26.56 \\
                              & Rewrite  & 27.60 & 28.32 & 28.51 & 28.58 & 28.64 & 28.51 & 28.52 \\
\midrule
\multirow{2}{*}{Qwen2.5 14B}  & TransDoc & 31.28 & 30.83 & 30.14 & 29.26 & 27.98 & 26.67 & 23.81 \\
                              & Rewrite  & 31.05 & 32.05 & 31.59 & 31.65 & 31.34 & 30.72 & 29.80 \\
\bottomrule
\end{tabular}
\caption{BLEU on En--Vi at every window size.}
\label{tab_appendix_bleu}
\end{table*}

\section{Limitations in Detail}
\label{app_limitations}

\paragraph{Language pairs}
Section~\ref{sec_window} varies $m$ from one to seven on En--Vi only,
because each point requires a separately trained adapter for each system
and model, and training an adapter at every window size for every model
is thirty-five runs per system. The three-pair comparison of
Table~\ref{tab_main} is at $m=4$. We therefore know that rewriting wins
at the conventional window size in all three pairs, and that the margin
grows with $m$ in one of them. En--Vi is the pair most distant
typologically from English of the three, and the direction of the effect
could differ for a closer pair.

\paragraph{What the protocol measures}
The $m$-to-$m$ window scores the last sentence and discards the rest, so
every number in this paper describes the translation of a sentence given
$m-1$ sentences of preceding source context. Nothing here bears on the
quality of the discarded sentences, on following context, or on
target-side context, all three of which appear in other formulations of
document-level translation. A protocol that scored the whole window would
also change the comparison, since direct translation would then be
credited for output that rewriting never sees.

\paragraph{Adaptation}
Each system receives a LoRA adapter trained on the validation set, as
described in Appendix~\ref{sec:appendix_format}. Its purpose is output format: the
smaller models do not reliably produce $m$ separable target sentences
without it, and the $m$-th sentence cannot be extracted. Adapters are
trained separately for each combination of system, window size and model
on identical data and settings, so neither system is better adapted than
the other. This does not rule out the possibility that adaptation
interacts with window size differently for the two systems, and results
obtained by prompting alone need not match ours.

\paragraph{The evaluation we do not report}
COMET and BLEU compare a sentence against a reference sentence and cannot
see consistency across sentences, which is one of the reasons document
context is used at all. We attempted to fill this gap with an
LLM-as-judge comparison, asking a large instruction-tuned model to say
which of the two systems was more consistent in rendering repeated source
terms within a window, and which translated the final sentence more
adequately. Each item was judged twice with the two systems exchanged
between positions, and a verdict was kept only when both orders agreed.
On the consistency question the judge returned a tie on nearly every
item; on adequacy about a third of items reversed under swapping. We
revised the prompt to require the judge to enumerate the repeated terms
and their renderings before giving a verdict, which made the tie rate
worse. We report this because a judge that is unstable under position
swapping should not be used to support a claim, and because the failure
is itself informative about how small the differences are that we are
asking a judge to see. Section~\ref{sec_examples} reads a small number of
segments by hand instead.

\end{document}